%% file: arxiv.tex
\documentclass[10pt,twocolumn,letterpaper]{article}

\usepackage[pagenumbers]{cvpr} 

\input{preamble}
\newcommand{\arxivversion}{}

\definecolor{cvprblue}{rgb}{0.21,0.49,0.74}
\usepackage[pagebackref,breaklinks,colorlinks,allcolors=cvprblue]{hyperref}
\usepackage{xurl}

\def\confName{CVPR}
\def\confYear{2027}

\title{\PhotoConceptARC: Can Photorealistic Analogies Improve Abstract Reasoning?}

\newcommand{\authorcolumn}[2]{%
  \shortstack[l]{\textbf{#1}\\\normalsize #2}%
}

\author{%
  \makebox[0.95\textwidth]{%
    \authorcolumn{Adrien Deliege\textsuperscript{*}}{University of Liège}%
    \hfill
    \authorcolumn{Claas Beger}{Inductive}%
    \hfill
    \authorcolumn{Philipp Mondorf}{LMU Munich \& MCML}%
    \hfill
    \authorcolumn{Marc Van Droogenbroeck}{University of Liège}%
  }%
}

\makeatletter
\patchcmd{\@maketitle}{\vskip .375in}{\vskip .20in}%
  {}{\PackageWarning{arxiv}{Title spacing patch did not apply}}
\makeatother

\begin{document}

\maketitle
\begingroup
  \renewcommand{\thefootnote}{\fnsymbol{footnote}}%
  \footnotetext[1]{Correspondence to
    \href{mailto:adrien.deliege@uliege.be}{\texttt{adrien.deliege@uliege.be}}.}%
\endgroup

\begin{strip}
    \centering
    \includegraphics[width=\textwidth]{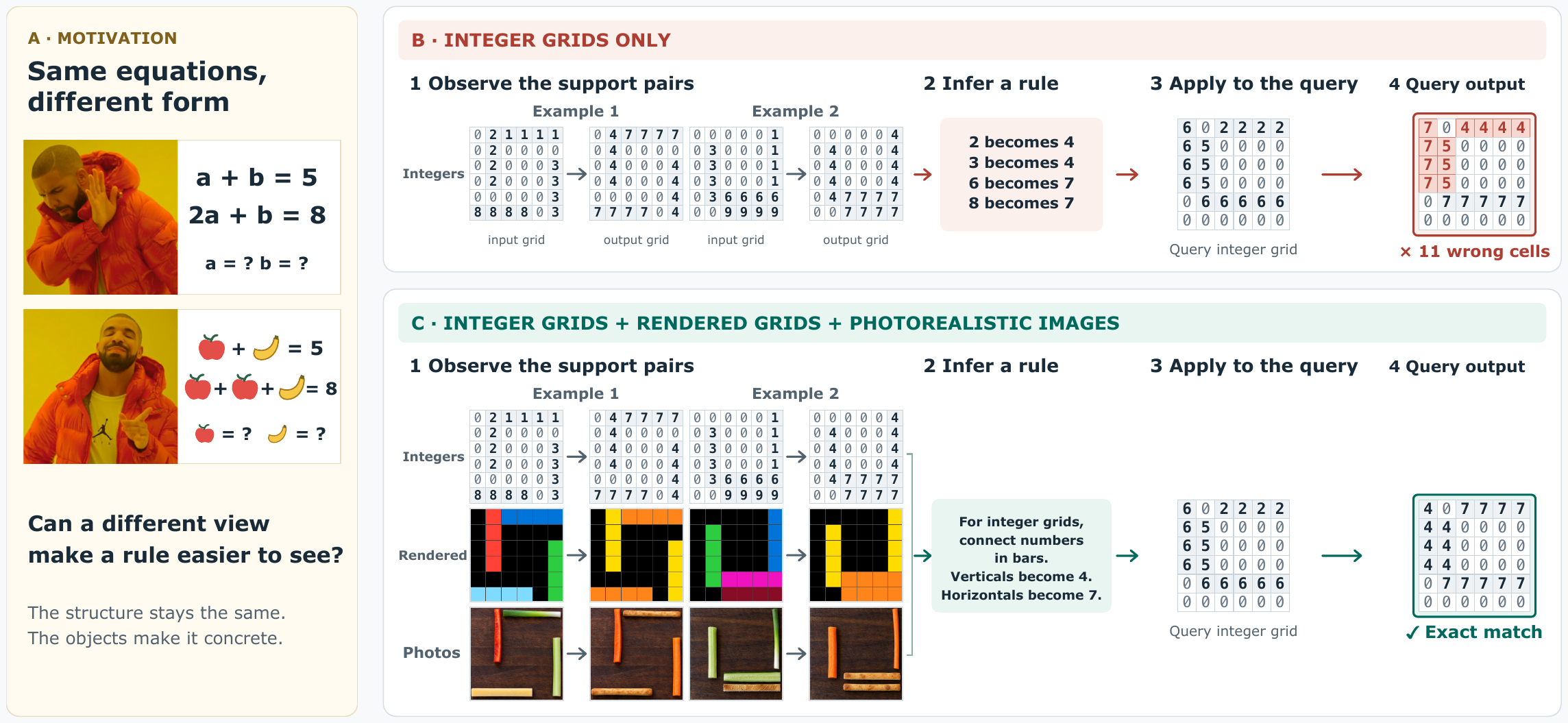}
    \captionsetup{hypcap=false}
    \captionof{figure}{\textbf{Can photorealistic analogies improve abstract reasoning?}
    An illustrative example adapted from ConceptARC's HorizontalVertical9 task.
    The number-based shortcut fails on the query grid. The rule based on bar
    orientation gives the correct output.}
    \label{fig:graphical-abstract}
    \captionsetup{hypcap=true}
\end{strip}

\input{sec/0_abstract}    
\input{sec/1_intro}

\input{sec/2_related_work}
\input{sec/3_method}

\input{sec/4_results}

\input{sec/5_conclusion}

\section*{Acknowledgments}
Adrien Deliege is an F.R.S.-FNRS postdoctoral researcher. This work used the computational resources of Lucia, the Tier-1 supercomputer of the Walloon Region, funded under grant No.~1910247.

\section*{LLM Usage Statement}

We used OpenAI Codex throughout the project to assist with research planning, literature searches, implementation and debugging of experimental and analysis code, server orchestration, preparation of figures and tables, and drafting and revising the manuscript.

As described in the paper, GPT-6.1 Sol in Codex helped formulate scene specifications and image-generation instructions for
\PhotoConceptARC{}. Codex's built-in image generation and editing tool produced the photorealistic images, which were inspected and revised through human review. We also experimented with FLUX.2 [klein] 4B and Qwen-Image-Edit-2511 for image generation.

We used Codex as an automated judge of model-generated rules and textual predictions of query outputs, as stated in the text. These evaluations included parallel review agents, and their agreement with human judgments is reported in the paper. The four open-weight models evaluated in our experiments and their inference settings are described in the experimental setup.

The authors take responsibility for the final manuscript, dataset, experimental procedures, and reported findings.

{
    \small
    \bibliographystyle{ieeenat_fullname}
    \bibliography{abbreviation-short,cvpr_paper_bibliography}
}

\input{sec/X_suppl}

\end{document}

%% file: preamble.tex
\usepackage{cuted}
\usepackage{caption}
\usepackage{xspace}
\usepackage{arydshln}

\newcommand{\PhotoConceptARC}{Photo-ConceptARC\xspace}
\newcommand{\suppref}[1]{Appendix~\ref{#1}}

%% file: sec/0_abstract.tex
\begin{abstract}
Benchmarks of abstract reasoning, like ARC-AGI or ConceptARC, express concepts such as counting or ordering through rules that transform integer grids, usually rendered as colored grids. These concepts also arise in everyday life images, where objects and their relationships may make the underlying rules easier to formulate. Therefore, we test whether photorealistic analogies can help large reasoning models solve abstract reasoning tasks. For that purpose, we design \PhotoConceptARC{}, a human-reviewed photorealistic adaptation of all 160 ConceptARC tasks. Then, we vary the support examples shown to four open-weight reasoning models, ask them to infer the rule underlying the tasks, and to apply their rules to held-out integer-grid queries. We found that adding our photos to integer-grid supports improves exact query accuracy for all four models, and that combining integer grids, rendered grids, and photos gives the highest performance for the best three models. To examine what models infer from photos alone, we asked human raters to assess their rules. They judged a vast majority of the rules
consistent with the support examples and, in an exploratory automated evaluation of photorealistic queries, we found that models have significant visual analogical reasoning capabilities, although there is room for improvement in both the models and the evaluation process. All in all, by expressing the same tasks as grids and everyday scenes, \PhotoConceptARC makes it possible to study how the way a problem is presented shapes both the rules models infer and the tasks they solve. It is \href{https://huggingface.co/datasets/AdrienDeliege/Photo-ConceptARC}{available on Hugging Face}.
\end{abstract}

%% file: sec/1_intro.tex
\section{Introduction}
\label{sec:intro}

Abstract reasoning allows us to recognize a common rule across different situations and apply it to a new one. We use this ability when we arrange objects by size, complete a pattern, or infer how a collection of objects has changed. The objects themselves can vary while the relationship between them stays the same. This ability to generalize from a few examples is also central to the development of more capable artificial intelligence.

Benchmarks such as ARC-AGI~\cite{Chollet2019OnThe-arxiv} and ConceptARC~\cite{Moskvichev2023TheConceptARC} study this ability
through transformations of small integer grids. Each task provides a few input--output support examples from which a solver (human or machine) must infer a rule and produce the outputs for new query inputs. In ConceptARC, these tasks involve concepts such as counting, ordering, symmetry, and containment. The format of ARC-like datasets allows an automated quantitative evaluation by comparing cell-wise predicted output grids with the ground-truth output grids. For language-based models, grids are represented as arrays of integers. For humans, they are usually displayed as colored grids, making their objects and spatial relationships directly visible. We will focus on ConceptARC as it organizes its tasks around 16 concepts tied to human perception. This provides both a set of transformation rules that can be expressed through recognizable objects and a basis for analyzing which concepts benefit from photorealistic representations (which we will shorten to ``photos'').

When it comes to people, the way a problem is presented can affect human reasoning. \citet{Kotovsky1985Why} showed that equivalent versions of the Tower of Hanoi can differ greatly in difficulty, partly because their representations impose different memory mechanisms. In mathematics education, \citet{Koedinger2004Real} found that, surprisingly, beginning algebra students solved story problems, usually considered more difficult by teachers, more successfully than equivalent symbolic equations. Familiar verbal representations helped students understand quantitative relationships and elicited the use of informal reasoning mechanisms for solving problems. Visual representations can also help make relationships more salient. \citet{Larkin1987Diagram} explain how diagrams can make information explicit and reduce the search and inference needed to solve a problem. These findings suggest that reasoning performance depends both on the underlying problem and on how its structure is presented to the person trying to solve it.

This motivates us to investigate the role of representation in abstract reasoning by multimodal models. An integer array, a colored grid, and a photorealistic image (which we will sometimes shorten as ``photos'') can express the same transformation while drawing attention to different properties. Numbers may suggest operations on values, whereas recognizable objects may make their shape, position, or relative size easier to describe. Moreover, multimodal models learn from large collections of images and accompanying text. Expressing a task through familiar objects could therefore help them draw on visual concepts acquired during training. Hence, can photo analogies help these models infer rules that generalize to new examples?

\textbf{To investigate this question, our contributions are:}
\begin{itemize}
    \item We introduce \href{https://huggingface.co/datasets/AdrienDeliege/Photo-ConceptARC}{\PhotoConceptARC{}}, a photorealistic adaptation of all 160 ConceptARC tasks across 16 concepts tied to human perception. Our generation and human review process produces 907 input--output pairs that preserve the intended transformations.

    \item We investigate how visual supports affect abstract reasoning in four open-weight large reasoning models. We vary the representations shown during rule induction while keeping integer-grid queries and evaluation fixed. Adding photos improves query accuracy for all four models, and combining integer grids, rendered grids, and photos is the best for three models. We further analyze failures and the transfer of induced rules across models.

    \item We examine the reasoning capabilities that exact grid scores may hide through a human study of rules inferred
    from photos. Raters judged 82\% of the rules consistent with the support examples, including many for tasks the same models failed to solve from integer grids. We further explore automated evaluation of their ability to apply these rules to unseen query photos.
\end{itemize}

%% file: sec/2_related_work.tex
\section{Related Work}
\label{sec:relatedwork}

\paragraph{Abstract reasoning across representations.} 
ARC-AGI~\cite{Chollet2019OnThe-arxiv} was the first dataset to design tasks as colored grids to evaluate the ability to infer transformations from a few input--output examples and apply them to new grids. Among ARC-like datasets that followed, ConceptARC~\cite{Moskvichev2023TheConceptARC} appeared a few years later, and organizes such tasks around 16 concepts tied to human perception, enabling analyses of understanding and generalization across related tasks, which motivates our choice to use it. More recently, \citet{mondorf2026conceptarcscalestudyingconceptual} extend this approach with ConceptARC-100, a larger collection of tasks covering the same concepts, and study the performance and internal representations of reasoning models. The representation of these tasks was shown to affect model performance. \citet{Beger2026DoAI} compare textual (integer sequences) and visual (rendered grids) representations of ConceptARC and examine whether models infer the intended abstractions. Their findings show that final-answer accuracy can hide differences in the rules models discover and their ability to apply them. We extend this investigation to photorealistic representations and combinations of modalities. By varying the supports during rule induction and keeping the integer-grid queries fixed, we measure how additional visual information affects abstract reasoning under a shared evaluation.

\paragraph{Visual analogies and photorealistic representations.} 
Visual analogy benchmarks study whether models can recognize and transfer relationships between images. VASR~\cite{Bitton2023VASR} uses natural images depicting situations and asks models to select the image that completes an analogy. Bongard-RWR+~\cite{Pawlonka2026Bongard} uses a generative pipeline to represent abstract Bongard concepts through realistic images. It provides a close connection to our use of image generation to express abstract concepts through recognizable objects. ARCANA~\cite{Chen2026ARCANA} further connects everyday concepts to abstract reasoning by requiring analogical mappings from real-world objects or phenomena to grid transformations. Learning transformations from visual examples has also been studied through visual prompting. \citet{Bar2022Visual} formulate this process as image inpainting, where a model completes a visual prompt containing example input--output pairs and a query input. Our work brings these directions together through \PhotoConceptARC, a photorealistic adaptation of the ConceptARC dataset. Each task retains its integer-grid representation and benefits from corresponding photorealistic examples, allowing us to examine both reasoning within the image domain and the contribution of those images to solving abstract grids.

\paragraph{Evaluating rule induction and execution.} 
Human studies of ARC-like tasks provide insights into abstract reasoning beyond final solution accuracy. H-ARC~\cite{legris2025harc} collected a large-scale dataset of human ARC solutions, including interaction traces and natural-language rule descriptions. \citet{ahn2026exploringhumanbehaviorabstract} examined human problem-solving trajectories, identifying diverse strategies and systematic error patterns. Building on human ARC data, \citet{legris2026symbolic} synthesized symbolic programs explaining human and model errors, identifying recurring patterns of oversimplification, incomplete rules, and incorrect feature dependencies. Other work examines inferred rules more directly. On Bongard problems, \citet{langenfeld2026bongards} study both classifying images given a rule and discovering the rule from examples. Building on these findings, we use human evaluations of rules inferred from photorealistic examples to assess whether models capture the underlying concepts and transformations, independently of exact grid prediction accuracy. Automated judges offer a way to extend such evaluations. \citet{Zheng2023Judging} study agreement between large language model judges and human preferences, while documenting biases and limitations. We assess agreement with human judgments on both rule correctness and query execution before using automated judgments to explore reasoning over the full photorealistic dataset.

%% file: sec/3_method.tex
\section{Method}
\label{sec:method}


\subsection{Image Generation Process}
\label{sec:imagegeneration-method}

Our first contribution is the production of a complete photorealistic version of the abstract ConceptARC dataset~\cite{Moskvichev2023TheConceptARC}, which we name \PhotoConceptARC. We preserve the original 160 analogical reasoning tasks across 16 concepts tied to human perception, totaling 427 support pairs and 480 query pairs (3 per task). Corresponding practical design choices and results are detailed in~\Cref{sec:imagegeneration-results}.

\begin{figure*}[t]
  \centering
  \includegraphics[width=\textwidth]{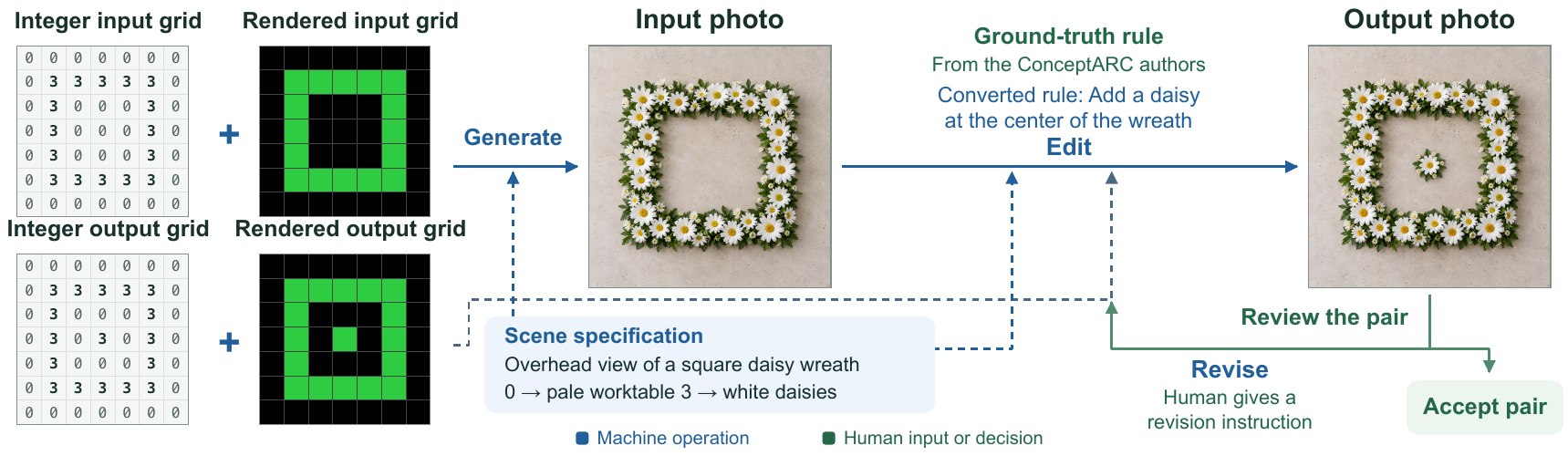}
  \caption{\textbf{From grids to photorealistic images.}
  The input integer grid, its rendered version, and the task's scene
  specification guide generation of the input photo. The generator
  then edits that photo using the output grid in both forms and the
  ConceptARC rule expressed in terms of the scene. In this example, the
  edit adds a daisy at the center of the wreath. A human reviewer accepts
  the pair or provides an instruction for revision.}
  \label{fig:photo-generation-pipeline}
\end{figure*}

\paragraph{Scene specifications.} 
For each ConceptARC task, we provided an LLM assistant with the original input--output integer grids and the intended ground-truth rule of the task, available from~\cite{Beger2026DoAI}. The LLM used these to write a photorealistic scene specification file in which the rule is expressed as a common real-life operation with recognizable objects and materials. For example, a rule that colors the center cell to match the surrounding outline became an instruction to add a small cluster of matching daisies at the center of a wreath, as shown in~\Cref{fig:photo-generation-pipeline}. The scene specifies what each grid value represents (\eg, $3\mapsto \text{white daisies}$), how cells are grouped into objects, and which constraints the photos need to preserve (\eg, spatial relationships). We used the same scene across the task's supports and queries, with $0$ representing the background. This scene specification guided both the generation of the input photos and the edits that produced the output photos, as explained below.

\paragraph{Input photo generation.}
For each input--output pair, we rendered the input integer grid as a color image, as usually displayed for ARC-like datasets~\cite{Chollet2019OnThe-arxiv,Moskvichev2023TheConceptARC}. Then, we provided a multimodal generative model with the input integer grid, its rendered grid, and the scene specifications, and requested generating our input image according to the specifications, with the rendered grid serving as layout reference. This is further illustrated in~\Cref{fig:photo-generation-pipeline}.

\paragraph{Output photo generation.}
We then provided the generated input photo to the same multimodal generative model as the image to edit, to preserve the appearance of the scene. We also provided the rendered output grid as a layout reference for the targeted output layout. The editing instructions included the output integer grid and the scene specifications, which includes, as said previously, the translation of the intended ConceptARC rule into the concrete instruction for that scene (see in~\Cref{fig:photo-generation-pipeline}).

\paragraph{Human review and revision.}
Finally, we inspected all photorealistic pairs alongside their rendered grids. We checked qualitatively whether the photos preserved the relevant objects and whether the intended transformation correctly applies to the input to produce the output while preserving unaffected parts of the scene. When we identified a discrepancy, we gave a precise instruction to the generative model for revising the problematic photos, as depicted in~\Cref{fig:photo-generation-pipeline}. We then inspected the revised pair and requested further edits where needed.

\subsection{Abstract Reasoning Protocol}
\label{sec:reasoning-method}

Our second contribution is the investigation of whether using image analogies (rendered grids and/or our photorealistic images) along integer grids help models solve more abstract ConceptARC reasoning tasks. For that purpose, we test various combinations of input modalities and different models, as detailed hereafter.

\begin{figure*}[t]
  \centering
  \includegraphics[width=\textwidth]{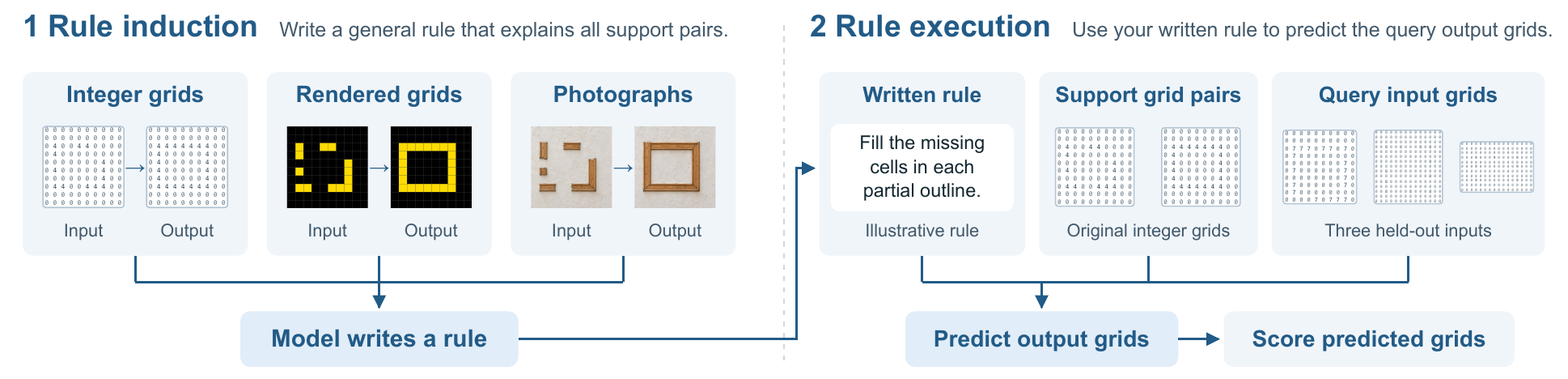}
  \caption{\textbf{Two-stage reasoning protocol.}
  The figure illustrates the condition that uses integer grids,
  rendered grids, and photos during rule induction. The written
  rule from \emph{rule induction} (Stage~1) enters \emph{rule execution} (Stage~2) alongside the original integer-grid
  support pairs and held-out query inputs. We score the predicted
  output grids by exact match to the reference grids.}
  \label{fig:two-stage-reasoning}
\end{figure*}

\paragraph{Two-stage reasoning protocol.}
We proceed in two stages, namely rule induction (Stage 1) and rule execution (Stage 2), depicted in~\Cref{fig:two-stage-reasoning}. In Stage~1, for rule induction, the model receives all support input--output pairs for a task from all the modalities studied (integer grids and optionally rendered grids and/or photorealistic images). When adding rendered grids (respectively photos), we explicitly indicate that they correspond to a rendered (respectively photorealistic) version of the grids, identifiable by ID name. The model is tasked to write a general rule that explains the transformations in the support pairs, such that they can later apply it to query integer grids. In Stage~2, for rule execution, in a separate request, the same model receives its written rule, the original support input--output pairs as integer grids, and the three held-out query input grids. It is tasked to predict the three query output grids by applying the rule provided, which explains the support pairs. 

\paragraph{Rule induction conditions.}
We present the same support pairs in five ways during Stage~1
(see \Cref{tab:reasoning-input-conditions} in \suppref{sec:method-extra}). The baseline condition is the integer grids alone, as done usually with ARC-like tasks. Then, we test integer grids with rendered grids and with photorealistic images. These conditions provide in total twice as many pairs (even if the same information in different forms is presented). Hence, to control that this number of pairs is not responsible for any measured improvements, we also test with a ``duplicated grid'' condition, where each integer grid pair is provided twice, without further notice. Finally, we also test the condition where all three modalities, \ie integer grids, rendered grids, and photos, are used. In Stage~2, all conditions receive the same integer-grid supports and queries, together with the rule produced in their  Stage~1. \Cref{fig:two-stage-reasoning} shows the condition that uses all three representations.

\paragraph{Evaluation.}
For each model and rule induction condition, we compute query accuracy over all 480 queries. As in standard ARC-AGI evaluations~\cite{Chollet2019OnThe-arxiv,Moskvichev2023TheConceptARC}, for a given input query, a predicted output grid is correct when its dimensions and every cell value match the ground-truth output grid. Missing or unparseable predictions count as incorrect. We also report task accuracy, that is, how many of the 160 tasks have all three queries correct, as in~\cite{arctasks}. We refrain from asking the models to generate rendered grids or photos since they unnecessarily increase the output token budget and can hardly be quantitatively evaluated against a ground truth. 

\paragraph{Disclaimer: no focus on absolute performances.} Contrary to common approaches with ARC-like tasks, we separate rule induction from execution to examine how the support representations affect both the inferred rules and the final predictions. This allows us to evaluate the rules independently and transfer them between models while keeping the queries fixed. Absolute performance is not our priority, nor is prompt optimization of frontier models.


\subsection{Human Rating of Rule Induction from Photos}
\label{sec:humanstudy-method}



Our third contribution examines the visual reasoning capabilities that integer-grid scores may obscure. Each model inferred one rule per task from the photo supports accompanied by their grid dimensions, giving 160 rules per model. Human raters assessed whether each rule explained the transformations in the support pairs and whether it mentioned the underlying ConceptARC concept.

\paragraph{Rating procedure.}
We recruited paid raters through CloudResearch Connect~\cite{Hartman2023Connect}. The study ran in five waves of 32 distinct tasks, with two tasks per concept in each wave. For each wave, three people rated all the rules provided by all the models we tested (see \Cref{sec:results}). One rater participated in all five waves. For each rule to rate, raters saw all photorealistic support pairs and the model's written rule. We did not show the model identity, the intended task rule, and the held-out queries. Raters judged whether the rule explained the changes in every support pair by choosing \emph{sufficiently specific}, \emph{plausible but underspecified}, \emph{contradicted by an example}, or \emph{cannot judge}. Then, raters saw the name and a brief description of the underlying concept. They also judged whether the rule mentioned the named concept using \emph{exact terms or close variants}, \emph{synonyms or implicit wording}, or if there was \emph{no mention} of the concept in the rule. \Cref{fig:human-rule-study} in \suppref{sec:method-extra} illustrates
the rating procedure.

\paragraph{Combining ratings.}
To determine if the rule explains the support pairs, we combined \emph{sufficiently specific} and
\emph{plausible but underspecified} into a single \emph{correct} category before taking the majority vote. Both ratings indicate that the rule is consistent with the examples, with the second allowing for missing
details that do not prevent the correctness of the rule. For instance, a rater judged the rule shown in \Cref{fig:human-rule-study} as underspecified and reported that it misses to specify that innermost objects are left untouched. Likewise, we grouped \emph{contradicted by an example} and \emph{cannot judge} as \emph{incorrect}. 

%% file: sec/4_results.tex
\section{Results}
\label{sec:results}


\subsection{Image Generation Results}
\label{sec:imagegeneration-results}

\paragraph{LLM assistant for scene specifications.} We used GPT-6.1 Sol (medium)~\cite{openai2026gpt61sol} to write scene specifications and translate the ground-truth grid rules into concrete transformations of the objects in each scene. Further details on scene and object selection are provided in \suppref{sec:datagen-extra}.

\begin{figure*}[t]
  \centering
  \includegraphics[width=\textwidth]{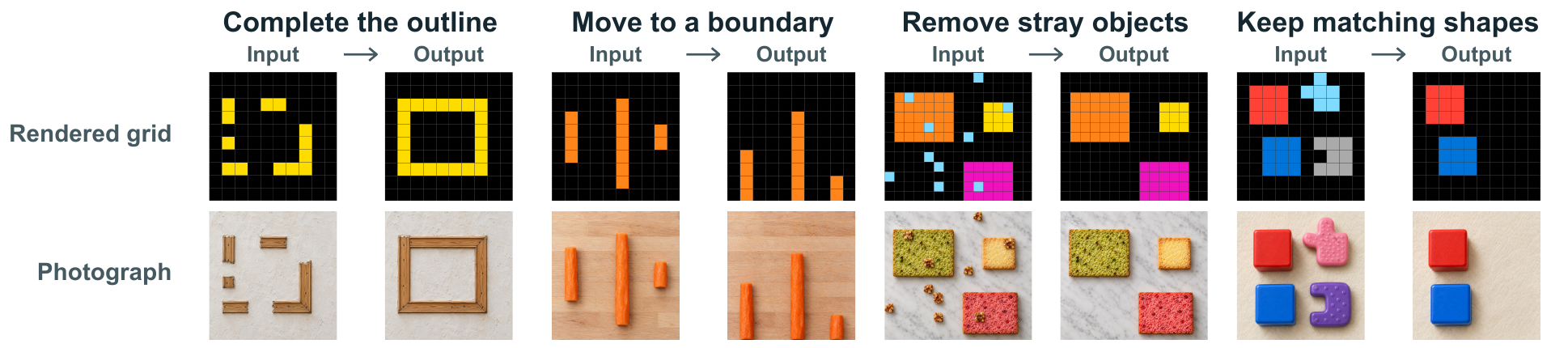}
  \caption{\textbf{Four released examples from \PhotoConceptARC.}
  Each panel shows the rendered input and output grids above the
  corresponding photos. The examples illustrate shape completion,
  movement to a boundary, noise removal, and shape matching.}
  \label{fig:conceptarc-photographic-gallery}
\end{figure*}

\paragraph{Multimodal generative models.}
We initially experimented with two open-weight models for the image generation process: Flux.2 [klein] 4B~\cite{blackforestlabs2026flux2klein4b} and Qwen-Image-Edit-2511~\cite{wu2025qwenimagetechnicalreport}. In our early tests, both models consistently failed to produce satisfactory photorealistic images, as illustrated in~\Cref{fig:photo-generation-failures} in \suppref{sec:datagen-extra}, even after several edits or variations in our generation pipeline. Eventually, we turned to the built-in image generation and editing tool in Codex~\cite{openai2026codeximagegen} prompted by GPT-6.1 Sol. It produced pairs that more faithfully preserved the task-relevant layout and transformation in our early trials. Of the 907 input--output pairs, 880 (97.0\%) were accepted without revision, 17 after one round, and 10 after two rounds. \Cref{fig:conceptarc-photographic-gallery} shows some examples of successful generations, and~\Cref{fig:conceptarc-photographic-revisions} in \suppref{sec:datagen-extra} shows some revisions that were needed.

\paragraph{Task meaningfulness.} In 6 of the 160 original ConceptARC tasks (3.75\%), with 4 being of the ``Count'' concept, the output ``solution'' to the task is encoded entirely in the dimensions of a background-only output grid. The corresponding photos show a bare surface cropped to the grid's aspect ratio. Grid cells provide an explicit unit for reading the answer, whereas a bare crop requires the viewer to infer how its proportions encode the result. This can make the photorealistic version less intuitive, as illustrated in~\Cref{fig:conceptarc-photographic-output-dimensions} in \suppref{sec:datagen-extra}. Still, these tasks only account for a very small portion of the dataset, hence we kept them as is to faithfully mimic ConceptARC.

\paragraph{Use of ground-truth rules.} An exploratory study on five ARC-AGI-1 tasks suggests that photorealistic pairs can also be generated without ground-truth rules, as detailed in the supplementary material.

\subsection{Abstract Reasoning Results}
\label{sec:reasoning-results}

\paragraph{Models and inference settings.}
We evaluate four open-weight multimodal models:
Qwen3.6-27B~\cite{qwen36}, Gemma 4 31B IT~\cite{gemma4},
Muse Glimmer 30B~\cite{muse}, and GLM-4.6V-Flash~\cite{glm46}.
Each model is evaluated under all five support conditions of~\Cref{tab:reasoning-input-conditions} and uses
the same checkpoint for rule induction and rule execution.
We ran all four checkpoints in BF16 without quantization, using their native text and image processing modules. We enabled thinking for Qwen, Gemma, and GLM, and selected the high reasoning setting for Muse Glimmer. 
Each request in either stage was limited to 32k generated tokens, including reasoning and the final answer, within
a configured context limit of 64k tokens. We used the same sampling settings for all four models in both stages: temperature $1.0$, top-$p=0.95$, top-$k=20$, and a
repetition penalty of $1.0$. Hence, the scores we report characterize each model under this setting rather than the best possible performance achievable by the models. 

\paragraph{Visual supports improve query accuracy.}
Adding either rendered grids or photos to integer grids consistently increased
exact query accuracy for all four models
(\Cref{tab:conceptarc-main-results}), with an advantage for photos for all models but GLM, and overall an improved
accuracy by $3\%$ to $9\%$ across models. Repeating the integer supports
improved query accuracy for Gemma and lowered it for the
other three models, and show little evidence that simply providing twice as many supports impact performance. Hence, this tends to indicate that rendered grids and photos actually contribute to the improvement. Interestingly, the condition with all three representations gave the highest query accuracy for Qwen,
Gemma, and Muse, with gains of $7.7\%$, $11.0\%$, and $6.7\%$ over their integer-grid baselines, while GLM achieved its highest query accuracy with rendered grids. 
Higher ConceptARC scores have been reported with larger inference
budgets~\cite{mondorf2026conceptarcscalestudyingconceptual}. 
We discuss these differences in~\suppref{sec:reasoning-extra}. Oddly, we note that GLM consistently underperforms compared to the other models in our experimental setting. 
Let us note that the training disclosures do not say whether ConceptARC was included in the training data of any of the four models, hence maybe GLM was less exposed to it than the others. 


\paragraph{Failure analysis.} Models sometimes returned unscorable outputs, including malformed grids, empty predictions, and responses that exhausted the token budget. GLM also frequently produced grids with incorrect dimensions or cell values, indicating that its low accuracy reflects difficulties beyond output formatting. A full failure analysis with examples is provided in \suppref{sec:reasoning-extra}.

\begin{table}[t]
  \centering
  \small
  \setlength{\tabcolsep}{2.5pt}
  \caption{\textbf{Exact query accuracy (\%)} on 480 ConceptARC queries per model
  and condition. Columns vary the representations shown during rule
  induction. Bold marks the highest observed accuracy for each model.
  The last column gives the percentage of scorable outputs across all
  five conditions (2,400 queries per model).}
  \label{tab:conceptarc-main-results}
  \begin{tabular}{@{}lrrrrr:r@{}}
    \toprule
    Model & Grids & \shortstack{Grids\\twice} &
    \shortstack{Grids +\\renders} & \shortstack{Grids +\\photos} &
    \shortstack{All\\three} & \shortstack{Scorable\\outputs \%} \\
    \midrule
    Qwen 3.6  & 70.63 & 68.75 & 75.42 & 76.04 & \textbf{78.33} & 97.75 \\
    Gemma 4 & 66.46 & 70.00 & 71.04 & 75.83 & \textbf{77.50} & 93.67 \\
    Muse Glim.  & 67.92 & 65.83 & 71.67 & 72.29 & \textbf{74.58} & 94.58 \\
    GLM 4.6  &  7.71 &  6.46 & \textbf{11.25} & 10.42 &  9.17 & 89.63 \\
    \bottomrule
  \end{tabular}
\end{table}

\paragraph{Visual supports improve task accuracy.}
Similarly to query accuracy, task-level accuracy also benefits from the visual supports for Qwen, Gemma, and Muse, while GLM barely solves any task. This time, adding photos gives a more noticeable advantage than renders, as shown in~\Cref{tab:conceptarc-task-results}. Using all three representations together gave the largest improvement for Qwen (96, up from 77) and Muse (79, up from 71). Gemma solved the most tasks with grids plus photos (88, up
from 72). We note that the increase in task-level accuracy was not guaranteed from the increase in query accuracy, since all the queries of a task need to be solved. This also makes it difficult to achieve higher performances, reinforcing the significance of the large benefits of the visual modality that we observe.

\begin{table}[t]
  \centering
  \small
  \setlength{\tabcolsep}{3.5pt}
  \caption{\textbf{Fully solved ConceptARC tasks} out of 160 per model and
  condition. A task counts as solved when all three query predictions
  are exact. Bold marks the best individual
  condition. The oracle union counts tasks fully solved by either
  Grids or All three.}
  \label{tab:conceptarc-task-results}
  \begin{tabular}{@{}lrrrrr:r@{}}
    \toprule
    Model & Grids & \shortstack{Grids\\twice} &
    \shortstack{Grids +\\renders} & \shortstack{Grids +\\photos} &
    \shortstack{All\\three} & \shortstack{Oracle\\union} \\
    \midrule
    Qwen 3.6  & 77 & 77 & 84 & 90 & \textbf{96} & 111 \\
    Gemma 4 & 72 & 75 & 78 & \textbf{88} & 87 & 96 \\
    Muse Glim.  & 71 & 63 & 70 & 76 & \textbf{79} & 95 \\
    GLM 4.6  &  2 & \textbf{4} &  3 &  3 &  2 & 4 \\
    \bottomrule
  \end{tabular}
\end{table}

\paragraph{Models do not optimally use visual supports.}
Compared with integer grids alone, using all three representations together solved
34 new tasks for Qwen and lost 15 initially solved (24 and 9 for Gemma, 24 and 16 for Muse, and 2 and 2 for GLM). The oracle union in~\Cref{tab:conceptarc-task-results} combines
tasks solved by either grids alone or with all three modalities. These results indicate that, while visual inputs are globally more beneficial than harmful, the models might not fully leverage them. In order to try to elicit a better usage of the visual modality, we randomly selected 5 unsolved tasks per model, and provided five
photorealistic supports per pair instead of just one, but the results remained comparable (in number of queries solved and in task-level failures). Alternatively, we tried explicitly asking models to leverage the three modalities in a more proactive and guided way, by inferring the rule based on photos first, then adapting it to the renders counterparts and finalizing it to solve grids (and we tried also the other way around), but we did not notice any tangible improvement either. Hence, our results indicate that visual inputs are beneficial, but making models use them optimally might be a real challenge.

\paragraph{Improvements across concepts.}
Relative to integer grids alone, combining all three representations yielded the largest average gains in query accuracy for Order, Count, HorizontalVertical, and TopBottom3D. The benefits varied across models: for InsideOutside, Qwen gained
seven correct query predictions while Muse lost five. At the task level, Count showed the largest average gain, and all four models improved on Order. More detailed analyses are provided in ~\suppref{sec:reasoning-extra}.


\paragraph{Rule transfer across models.}
Finally, we wondered whether the benefit of visual supports is only valid for the model that produces and executes the induced rule, or if it transfers when another model executes the rule. Our pipeline (\Cref{fig:two-stage-reasoning}) allows for such a study. We randomly selected 64 ConceptARC tasks (ensuring 4 per concept) and passed each rule induced by a model to the other three models. For each author--executor pairing, we compared the results obtained on the integer queries from rules inferred from integer grids alone with rules inferred from all three modalities. Rules inferred with all three representations yielded more successful query predictions (resp. tasks solved) in 11 (resp. 10) of the 12 cross-model pairs
(see \Cref{tab:conceptarc-transfer-query-matrix} and \Cref{tab:conceptarc-transfer-task-matrix} in \suppref{sec:reasoning-extra}). For example, Gemma
went from 41 to 74 correct predictions out of 192 queries when executing
GLM's rules. These gains show that another model can use information
conveyed by the written rule of a given model, and that rules originating from the three representations are usually more informative, regardless of the model that produced it. 

The GLM results are intriguing, and illustrate how much the outcome depends on both the
rule author and the executor. Indeed, GLM becomes much more capable when applying other models' rules than its own, which highlight the increased quality of other models' rules, but GLM does not benefit much from the rules coming from the three modalities. Likewise, a curious observation is that the other models are much better than GLM at applying its rules, and benefit largely from the three modality-based rules.
Hence, we can wonder whether the strict evaluation of perfect cell-wise correctness per grid could be an evaluation too harsh, that hides some rule induction capabilities of the models, in particular GLM in our case. Hence, to assess the rules themselves, we next asked human raters whether rules inferred from photos explained the support pairs.

\begin{table}[t]
  \centering
  \small
  \setlength{\tabcolsep}{3pt}
  \caption{\textbf{Rule transfer results.} Query successes by rule author (row) and executor (column),
  out of 192 per pairing. Each cell shows the count for Grids
  followed by All three.}
  \label{tab:conceptarc-transfer-query-matrix}
  \begin{tabular}{@{}lrrrr@{}}
    \toprule
    Author & Qwen & Gemma & Muse & GLM \\
    \midrule
    Qwen & \(139\to149\) & \(137\to145\) & \(144\to151\) & \(44\to48\) \\
    Gemma & \(137\to151\) & \(130\to149\) & \(127\to148\) & \(45\to44\) \\
    Muse & \(143\to147\) & \(124\to138\) & \(132\to145\) & \(37\to40\) \\
    GLM & \(46\to72\) & \(41\to74\) & \(55\to71\) & \(19\to21\) \\
    \bottomrule
  \end{tabular}
\end{table}

\subsection{Human Study Results}
\label{sec:humanstudy-results}


\paragraph{Models are good at rule induction in visual analogical reasoning.}
We first assessed what models inferred from photorealistic supports by
examining their written rules independently of their performance on
the query grids. Overall, majority votes of our raters judged 525 of 640 rules inferred from photos alone
correct (82.0\%), with correctness defined in~\Cref{sec:humanstudy-method}. The correctness rate was high for Qwen (86.3\%), Gemma (90\%), and Muse (88.8\%). Perhaps surprisingly, it was decent (63.1\%) for GLM (\Cref{tab:photo-rule-human-ratings}), which contrasts with the previous grid-based results, although the cross-model evaluation already teased that it was capable of producing valuable rules and that the strict evaluation might be too penalizing.

\paragraph{Presence of the underlying concept.}
Likewise, the correct ConceptARC concept was rated explicitly or implicitly present in 90\% or more of the rules for the first three models, and for about two thirds of the rules for GLM (\Cref{tab:photo-rule-human-ratings}). This suggests that the models' rules generally captured the intended concept behind the task and expressed it (without being asked to) in terms that human raters could recognize.


\begin{table}[t]
  \centering
  \small
  \setlength{\tabcolsep}{2pt}
  \caption{\textbf{Human majority judgments} of the 160 rules produced by each
  model from the photo support pairs only. Explicit and Implicit
  each require two votes for that label. Present combines both labels
  before the majority vote, which also includes the 34 rules with one
  explicit, one implicit, and one absent vote.}
  \label{tab:photo-rule-human-ratings}
  \begin{tabular}{@{}lrr:rrr@{}}
    \toprule
    & \multicolumn{2}{c}{Rule judgment}
    & \multicolumn{3}{:c@{}}{Underlying concept} \\
    \cmidrule(lr){2-3} \cmidrule(lr){4-6}
    Model & Correct & Incorrect & Explicit & Implicit & Present \\
    \midrule
    Qwen  & 138 (86.3\%) & 22 & 65 & 67 & 144 (90.0\%) \\
    Gemma & 144 (90.0\%) & 16 & 66 & 71 & 144 (90.0\%) \\
    Muse  & 142 (88.8\%) & 18 & 51 & 94 & 149 (93.1\%) \\
    GLM   & 101 (63.1\%) & 59 & 33 & 64 & 108 (67.5\%) \\
    \midrule
    Total & 525 (82.0\%) & 115 & 215 & 296 & 545 (85.2\%) \\
    \bottomrule
  \end{tabular}
\end{table}


\paragraph{How to automatically assess rule execution?} Human ratings are tedious and only assess whether a rule explains the supports. To examine its application to unseen queries, we explored an automated evaluation of textual predictions of output photos. For that purpose, we used GPT 6.1 Sol, which was used to generate \PhotoConceptARC, as an LLM-as-a-judge. First, we asked it to evaluate the 640 rules as the human raters did. It agreed with the human raters majority on rule correctness 86.1\% (from 82\% for GLM to 90\% for Gemma) of the cases and on concept presence in 92.2\% (from 82\% for GLM to 96\% for Gemma) of the cases. Since these percentages are relatively higher than an uninformed baseline, we hypothesized that this model can be used to evaluate predictions on queries. Hence, each of the four models predicted, based on its rule, a textual description of what a potential output image might look like for a given query, and the answer was judged by GPT 6.1 Sol. It compared the descriptions with the target output photos produced for the task.

GPT 6.1 Sol rated $62.2\%$ of the predictions as correct, $18\%$ partially correct, and the rest incorrect, uncertain, or unavailable. On a random subset of 300 predictions that we evaluated, the model agreed with us 89\% of the time. For task-level performance, Qwen had the most tasks with all three descriptions correct, followed by Gemma, Muse, and GLM (\Cref{tab:photo-query-execution}). Across models, all three query descriptions were judged correct in $52.4\%$ of the cases where human raters accepted the rule, and in only $9.6\%$ where they rejected it. The pattern held for all four models, suggesting that rules consistent with the supports are more likely to generalize to unseen queries.
GLM's 39.4\% query correctness rate is much higher than its query accuracy
on integer grids. The difference may reflect both the photorealistic
representation and the use of semantic judgments
instead of exact cell-wise scoring. Drawing on these results, we hope that \PhotoConceptARC{}
will support the development of automated metrics for
visual analogical reasoning.

\begin{table}[t]
  \centering
  \small
  \setlength{\tabcolsep}{2pt}
  \caption{\textbf{GPT 6.1 Sol judgments} of photo-only query descriptions against the
  reference photos. Percentages use all 480 planned queries per
  model and 1,920 overall. The last column counts tasks with all three
  descriptions judged correct.}
  \label{tab:photo-query-execution}
  \begin{tabular}{@{}lrrrrrr@{}}
    \toprule
    Model & Correct & Partial & Incorrect & Uncertain & Unavail.
          & \shortstack{All three\\correct} \\
    \midrule
    Qwen  & 75.6\% & 15.0\% &  9.2\% & 0.2\% &  0.0\% & 96/160 \\
    Gemma & 70.8\% & 16.9\% &  9.0\% & 0.4\% &  2.9\% & 86/160 \\
    Muse  & 62.9\% & 14.0\% & 21.0\% & 2.1\% &  0.0\% & 62/160 \\
    GLM   & 39.4\% & 26.3\% & 24.4\% & 0.0\% & 10.0\% & 42/160 \\
    \midrule
    Total & 62.2\% & 18.0\% & 15.9\% & 0.7\% &  3.2\% & 286/640 \\
    \bottomrule
  \end{tabular}
\end{table}

%% file: sec/5_conclusion.tex
\section{Conclusion}
\label{sec:conclusion}

We introduced \PhotoConceptARC{} to investigate whether expressing abstract tasks through familiar objects and scenes can help large reasoning models solve them. By pairing photorealistic examples with the original ConceptARC grids, we studied how different representations influence the rules models infer and their ability to apply those rules to unseen queries. Adding photorealistic supports improved integer-grid query accuracy for all four models, and combining grids, renders, and photos performed best for three of them. These benefits also carried through written rules when another model executed them, suggesting that visual supports can help models formulate more useful rules. Human ratings further showed that models often inferred meaningful rules from photos, even when their grid performance was low. Together, these findings highlight the role of representation in abstract reasoning and the value of examining both what models infer from examples and how they use that knowledge.

These benefits remain uneven. Adding modalities can disrupt previously successful solutions, and our targeted experiments with more images and guided prompting brought little improvement. Some tasks are also difficult to express naturally through photos, and automated evaluation of photorealistic reasoning requires further validation. Our results motivate better methods for combining representations, transferring inferred rules across domains, and evaluating rule induction and execution. We hope that \PhotoConceptARC{} will support these investigations.

%% file: sec/X_suppl.tex
\clearpage
\ifdefined\arxivversion\else
  \setcounter{page}{1}
\fi
\maketitlesupplementary

\raggedbottom
\setcounter{topnumber}{4}
\setcounter{totalnumber}{6}
\setcounter{dbltopnumber}{4}
\renewcommand{\topfraction}{0.95}
\renewcommand{\dbltopfraction}{0.95}
\renewcommand{\textfraction}{0.05}
\renewcommand{\floatpagefraction}{0.75}
\renewcommand{\dblfloatpagefraction}{0.75}
\setlength{\floatsep}{10pt plus 2pt minus 2pt}
\setlength{\textfloatsep}{12pt plus 2pt minus 2pt}
\setlength{\dblfloatsep}{10pt plus 2pt minus 2pt}
\setlength{\dbltextfloatsep}{12pt plus 2pt minus 2pt}
\makeatletter
\setlength{\@fptop}{0pt}
\setlength{\@dblfptop}{0pt}
\makeatother

\appendix 

\section{Additional Method Details}
\label{sec:method-extra}

\subsection{Support Representations}
\label{sec:supp-support-representations}

\Cref{tab:reasoning-input-conditions} summarizes the five conditions
used during rule induction. In every condition, rule execution uses
the integer-grid support pairs and query inputs.

\begin{table}[!htbp]
  \centering
  \small
  \caption{\textbf{Support representations} supplied during rule induction.
  Rendered grids are color images of the integer arrays.}
  \label{tab:reasoning-input-conditions}
  \begin{tabular}{@{}ll@{}}
    \toprule
    Condition & Support representations \\
    \midrule
    Grids           & Integer grids \\
    Grids twice     & Two copies of the integer grids \\
    Grids + renders & Integer grids and rendered grids \\
    Grids + photos  & Integer grids and photos \\
    All three       & Integer grids, renders, and photos \\
    \bottomrule
  \end{tabular}
\end{table}

\paragraph{Rule description and accompanying information.}
During rule induction, we ask the models to provide a structured response containing a free-text \texttt{rule} field describing the inferred complete transformation that maps the inputs to the outputs. We also ask for fields specifying the entities (``objects'') undergoing a transformation, the transform in question, the invariants of the task, and the output format. The response also includes checks against the support examples, possible ambiguities, and a confidence estimate. In the main reasoning experiments, the complete final response is supplied to the execution stage, alongside the integer support pairs and query inputs. In contrast, the human study evaluates the text of the
\texttt{rule} field (produced from photorealistic images).

\subsection{Human Rating Procedure}
\label{sec:supp-human-rating}

\begin{figure*}[!tp]
  \centering
  \includegraphics[width=\textwidth]{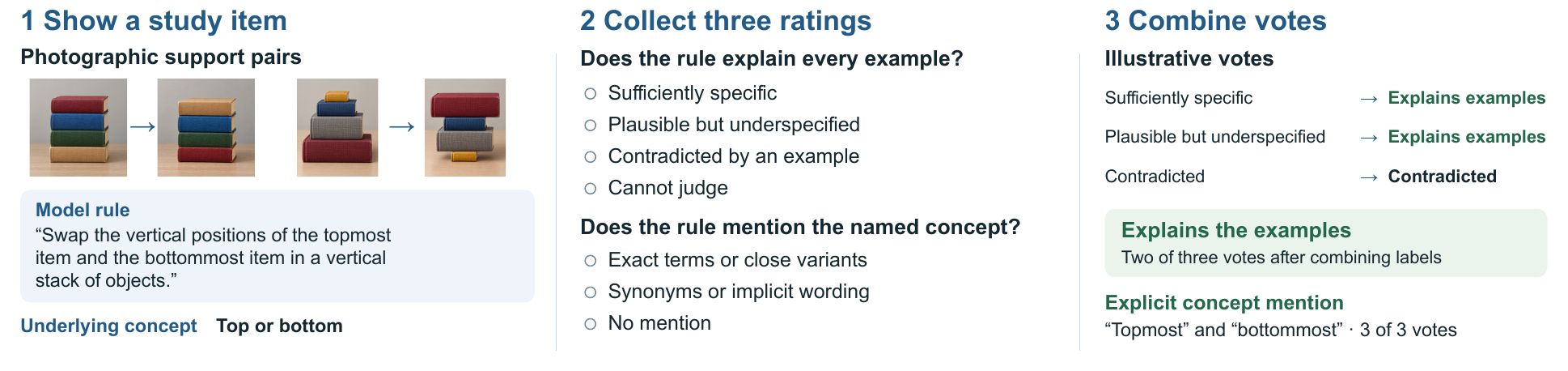}
  \caption{\textbf{Human evaluation of rules inferred from photos only.}
  Three raters saw the photo support pairs and the model's written
  rule. They judged whether the rule
  explained every pair. Then they saw the concept (displayed under the rule for convenience here) and judged whether it mentioned the concept. To determine if the rule is globally \emph{correct} or \emph{incorrect}, we combined \emph{sufficiently specific} and
  \emph{plausible but underspecified} votes together as correct, as well as \emph{contradicted by an example} and \emph{cannot judge} together as \emph{incorrect}, before taking the majority vote.
  The right panel shows illustrative votes for both judgments.
  In the example rule, ``topmost'' and ``bottommost'' explicitly
  refer to the underlying concept, \emph{Top or bottom}.}
  \label{fig:human-rule-study}
\end{figure*}

\Cref{fig:human-rule-study} illustrates the information presented to
raters, the judgments collected, and how their votes were combined.

\paragraph{Scope of the human evaluation.}
We focused the human study on photo-induced rules, which participants could assess against recognizable objects and transformations. We refrained from asking participants to assess grid-induced rules because we noticed that many of them describe detailed procedures involving cell indices, bounding boxes, and conditional calculations. For example, Muse's rule for HorizontalVertical5 defines a bounding box $B$ and counts cells along its sides using expressions such as
\[
\texttt{top}
= \left|\{(r_{\min},c)\in B :
           \texttt{grid}[r_{\min},c]=4\}\right|.
\]
It similarly computes \texttt{bottom}, \texttt{left}, and \texttt{right}, then compares $H=\texttt{top}+\texttt{bottom}$ with $V=\texttt{left}+\texttt{right}$ to select the transformation. Assessing this rule requires interpreting the notation and checking the resulting calculations against each support grid. Such an evaluation would require additional participant instructions and greater familiarity with mathematical notation and grid-based procedures, and would likely require more annotation time than our study budget allowed.

\paragraph{Ethics and consent.}
Participants were recruited through CloudResearch Connect and
explicitly consented before beginning, after receiving information
about the task, voluntary participation, data collection, and
possible sharing of de-identified ratings. They could stop and
return their submission on Connect. Completion rewards were
US\$20 in the first wave and US\$27 in subsequent waves of 128 rules to review.
We recorded platform identifiers, ratings, optional comments,
and response timestamps, and asked participants not to include
personal information in comments.
No institutional ethics review was sought before data collection,
as we considered the activity a low-risk online annotation study
of model-generated descriptions and synthetic images.

\section{Image Generation Studies}
\label{sec:datagen-extra}

\subsection{Scene Specifications}
\label{sec:supp-scene-specifications} In practice, we used GPT-6.1 Sol (medium)~\cite{openai2026gpt61sol} as our LLM assistant for the scene specifications step. Specifying the scene can be done manually to obtain a particular scene, but we found that this model was sufficiently good to scale the process automatically. Besides, some ConceptARC tasks involve concepts that are better suited for some everyday objects than others (\eg, extending an object to a boundary works better for a plant that grows than for a rigid object that needs to be deformed). We believe that modern LLMs are sufficiently good to determine which everyday scene can fit a particular abstract task. Likewise, we used the same model to turn the ground-truth rules related to the integer grids into plausible transforms in the photorealistic context. Our early investigations did not reveal any skill issue in that regard.

\subsection{Generation Failures and Human Revisions}
\label{sec:supp-generation-revisions}

\begin{figure*}[!tp]
  \centering
  \includegraphics[width=\textwidth]{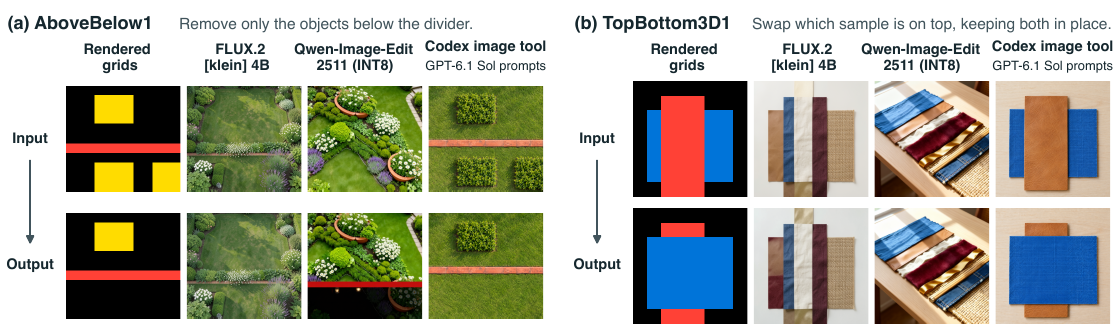}
  \caption{\textbf{Model comparison} on two examples of photorealistic analogy generation, showing failures of FLUX and Qwen.
  (a) \textbf{AboveBelow1:} FLUX leaves the plants below the divider in
  place, while Qwen darkens the region and leaves plants visible.
  (b) \textbf{TopBottom3D1:} Neither FLUX nor Qwen swaps which sample
  is on top. The Codex with GPT-6.1 Sol pairs show the intended edits.}
  \label{fig:photo-generation-failures}
\end{figure*}

\begin{figure*}[!tp]
  \centering
  \includegraphics[width=\textwidth]{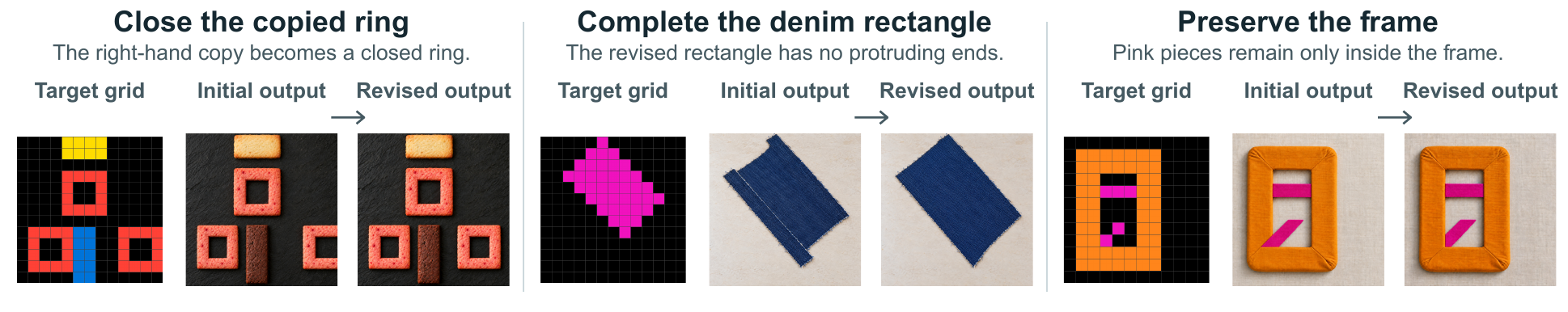}
  \caption{\textbf{Examples of revisions} made after human review. From left to
  right, the revisions close the copied ring, complete the denim rectangle
  without protruding ends, and remove the pink fragment crossing the frame. Each panel shows
  the target grid, the original photorealistic output, and the revised
  output included in the release.}
  \label{fig:conceptarc-photographic-revisions}
\end{figure*}

\Cref{fig:photo-generation-failures} compares examples from our
FLUX, Qwen, and Codex trials. \Cref{fig:conceptarc-photographic-revisions}
shows how human feedback corrected task-relevant details in generated pairs.

\subsection{Tasks Whose Answers Depend on Output Dimensions}
\label{sec:supp-output-dimensions}

\begin{figure*}[!tp]
  \centering
  \includegraphics[width=\textwidth]{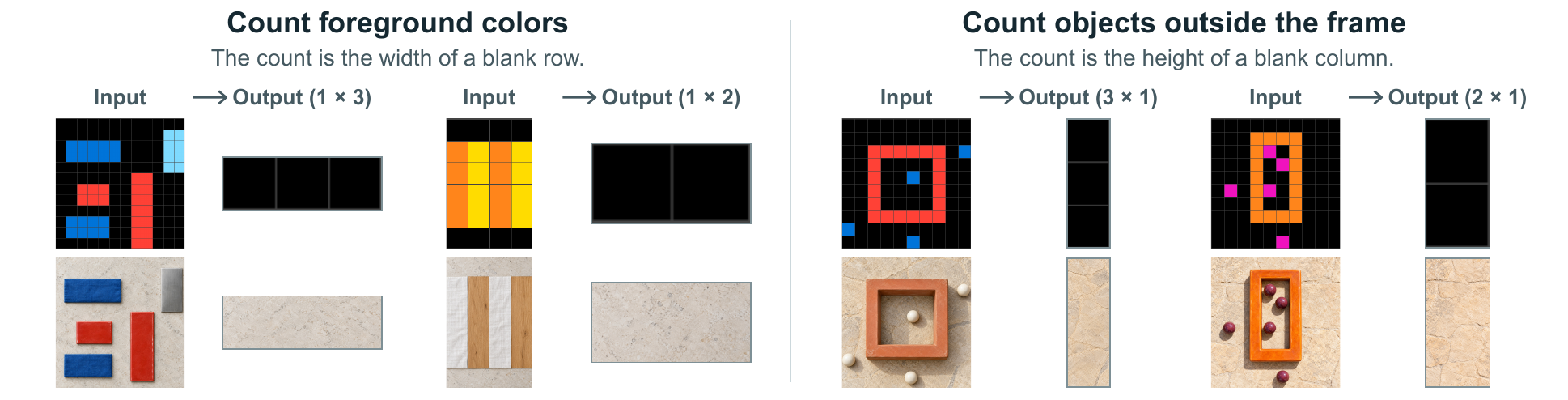}
  \caption{\textbf{Cases where output dimensions encode the answer.} In Count4
  (left), the number of foreground colors gives the width of a blank
  grid row. In InsideOutside1 (right), the number of objects outside
  the frame gives the height of a blank grid column. Output labels give
  grid dimensions as height by width. The photorealistic outputs preserve
  these aspect ratios using bare surface crops. A viewer must infer
  the framing convention from the examples to interpret the crops as
  counts.}
  \label{fig:conceptarc-photographic-output-dimensions}
\end{figure*}

\Cref{fig:conceptarc-photographic-output-dimensions} illustrates
the difficulty of expressing counts through the dimensions of
background-only outputs. In the photos, the answer is conveyed
through the aspect ratio of a bare surface.

\subsection{Generation without Ground-Truth Rules}
\label{sec:supp-without-rules} 
\begin{figure*}[!tp]
  \centering
  \includegraphics[width=\textwidth]{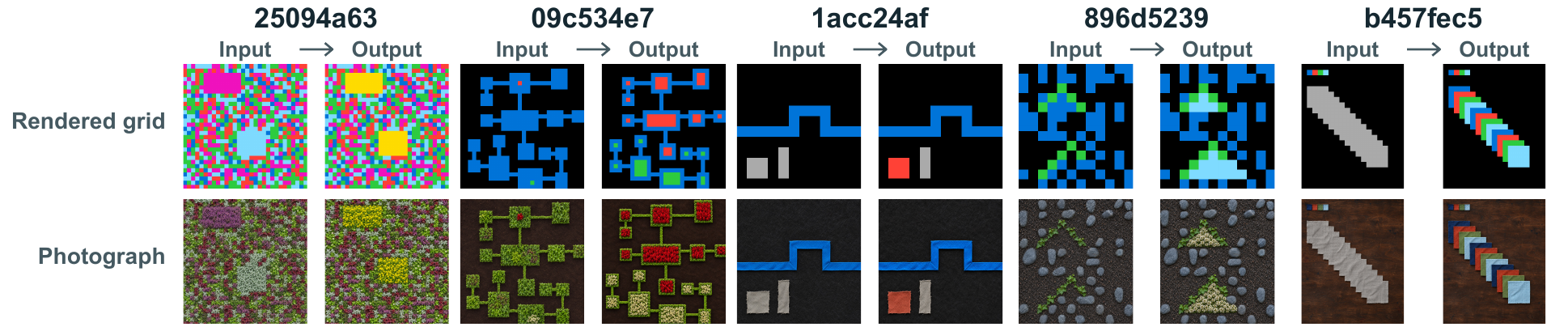}
  \caption{\textbf{Photorealistic conversions of the five ARC tasks} used in
  the instruction ablation. Each panel shows one support pair, with
  rendered grids above the corresponding photos.}
  \label{fig:arc-instruction-ablation-gallery}
\end{figure*}

It could be argued that the need for the ground-truth rule limits the scalability of the approach to other ARC-like datasets. However, subsequent experiments revealed that Codex with GPT 6.1 Sol might not necessarily need the rule underlying a task to produce valid photorealistic input-output pairs. Indeed, to test this, we conducted a small  study without ground truth rules. For that, we randomly selected five ARC-AGI-1 tasks that were not solved by any frontier model from~\cite{arctasks}. We tested the model on them, it produced, according to our manual assessment, four incomplete or incorrect rules and one correct. We used our process to generate photorealistic images with the rules it inferred, they are depicted in ~\Cref{fig:arc-instruction-ablation-gallery} (the correct rule was obtained for the rightmost task). Regardless of the rule correctness, the images are arguably satisfactory generations too, although the model self-reportedly being less confident in its productions. We attribute this qualitative success to the fact that the production of the images might amount to a local texturing and recoloring of the available rendered grids into photorealistic compositions and that the model is capable enough to keep objects consistency between inputs and outputs. A full-scale study of the usefulness of ground-truth rules was out of scope and is left for future works.

\section{Additional Abstract Reasoning Results}
\label{sec:reasoning-extra}

\subsection{Comparison with Prior Inference Settings}
\label{sec:supp-prior-inference} One prior work reports performances of large reasoning models on ConceptARC from integer grids~\cite{mondorf2026conceptarcscalestudyingconceptual}. Compared to our results, it reports a query accuracy of $79\%$ for Gemma 4 31B, and up to $86\%$ for the 3.5 version of Qwen (Qwen3.5-27B). However, the inference setup is more generous, with up to 64k tokens per query, 50k token reasoning cap, and allowed tokens past that cap to produce an answer, which likely contributes to the difference, without invalidating our study.

\subsection{Rule Execution Failures}
\label{sec:supp-execution-failures} 

\begin{figure*}[!tp]
  \centering
  \includegraphics[width=\textwidth]{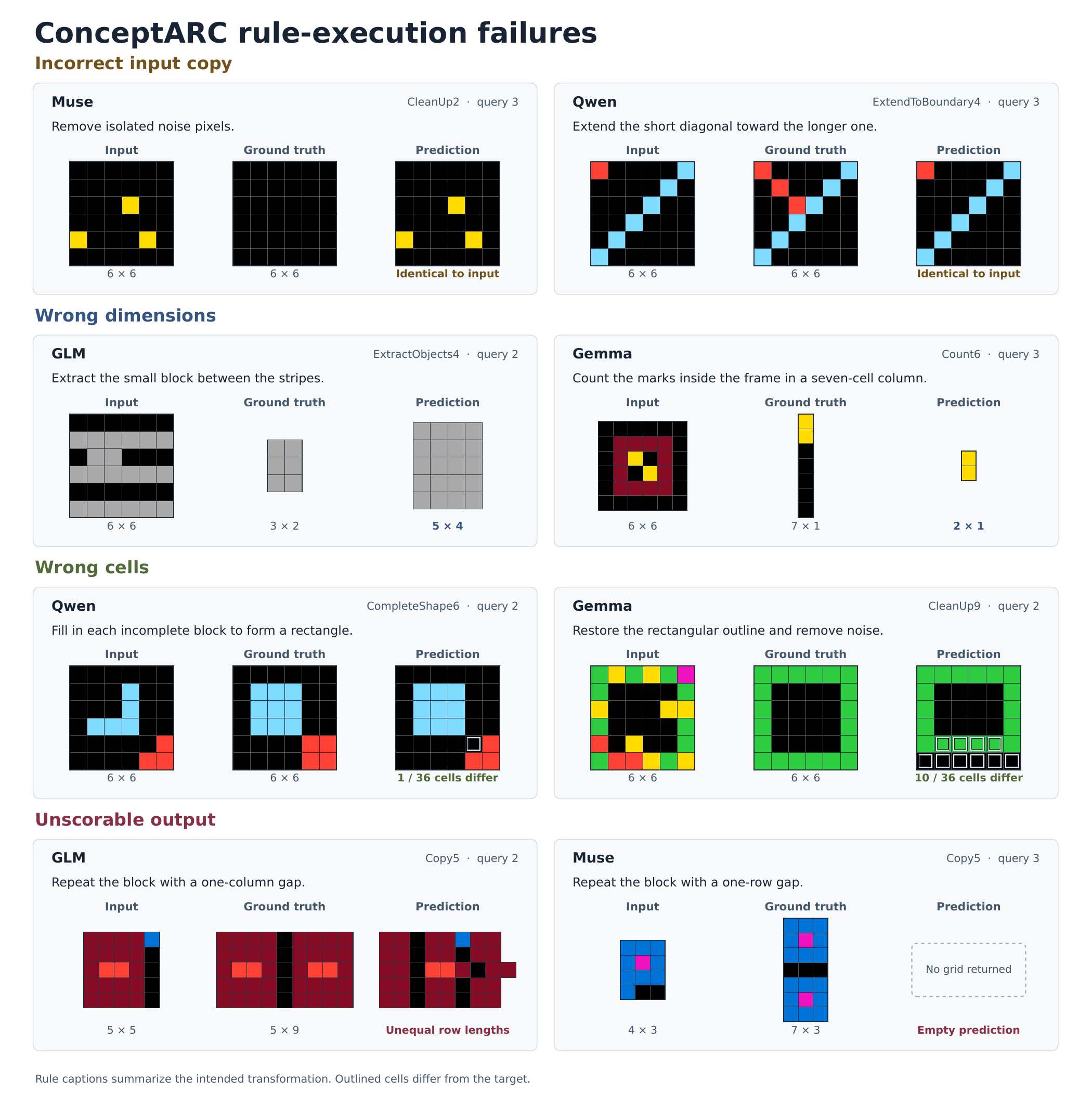}
  \caption{\textbf{Illustrative failure cases.} Each panel shows the query input,
  ground-truth output, and model prediction beneath a short description
  of the intended rule. The rows show incorrect input copies,
  predictions with wrong dimensions, correctly sized predictions with
  incorrect cells, and unscorable outputs. Outlined cells differ from
  the ground truth. The two unscorable examples show a prediction with
  unequal row lengths and a response with no predicted grid.}
  \label{fig:conceptarc-failure-cases}
\end{figure*}

\paragraph{Output formatting and prediction errors.} To understand where failures come from, in particular for GLM, we analyzed the failure types of each model. First, we note that models did not always return a scorable output grid (see \Cref{tab:conceptarc-main-results}). Of the 585 unscorable queries, 226 had invalid grid representations (including 182 with unequal row lengths), 224 had empty or missing grid predictions, 63 returned prose or a single value, and 72 had no completed rule-execution response due to exhausted token budget (see \Cref{tab:conceptarc-unscorable-by-model}). Among scorable but incorrect grids, we assigned each error to the first applicable category in the following order: the model just copied the input (when changes were needed); produced a grid with incorrect dimensions; or produced a grid with the correct dimensions but at least one incorrect cell (see \Cref{tab:conceptarc-scorable-error-distribution}). Qwen and Gemma errors concentrated in the latter category, Muse had a high fraction of copied inputs compared to the other models, and GLM produced comparably many wrong sized grids. When they occurred, wrong-size errors were on average the largest with Qwen (mean absolute row error plus mean absolute column error of 5.9, and 4.2 for GLM, 3.3 for Gemma, 3. for Muse). When cells were wrong, GLM had on average 23\% of the grid cells wrong, while the other models had only between 13\% and 14\%. Overall, these failure analyses indicate that GLM's low query accuracy reflects difficulties beyond grid formatting. Even when it returned a scorable grid, it more often got the dimensions wrong than the other models did, and its correctly sized but incorrect grids contained a larger fraction of wrong cells. Examples of failure cases are provided in \Cref{fig:conceptarc-failure-cases}.

\begin{table}[!htbp]
  \centering
  \small
  \setlength{\tabcolsep}{1.5pt}
  \caption{\textbf{Unscorable queries} across the five support conditions.
  Parentheses under Invalid grid count grids with unequal row lengths.
  Percentages use 2,400 queries per model and
  9,600 overall.}
  \label{tab:conceptarc-unscorable-by-model}
  \begin{tabular}{@{}lrrrrr@{}}
    \toprule
    Model & \shortstack{Invalid\\grid} & \shortstack{Empty\\prediction}
          & \shortstack{Prose or\\scalar}
          & \shortstack{Tokens\\exhausted} & Total \\
    \midrule
    Qwen  & 2 (2)     &   6 & 16 & 30 &  54 (2.25\%) \\
    Gemma & 20 (20)   &  97 & 32 &  3 & 152 (6.33\%) \\
    Muse  & 4 (3)     &  81 &  9 & 36 & 130 (5.42\%) \\
    GLM   & 200 (157) &  40 &  6 &  3 & 249 (10.38\%) \\
    \midrule
    Total & 226 (182) & 224 & 63 & 72 & 585 (6.09\%) \\
    \bottomrule
  \end{tabular}
\end{table}

\begin{table}[!htbp]
  \centering
  \small
  \setlength{\tabcolsep}{3.5pt}
  \caption{\textbf{Distribution of scorable wrong grids} across the five support
  conditions. Percentages are computed over each model's scorable
  wrong grids.}
  \label{tab:conceptarc-scorable-error-distribution}
  \begin{tabular}{@{}lrrrr@{}}
    \toprule
    Model & \shortstack{Scorable\\wrong grids}
          & Input copy & Wrong size & Wrong cells \\
    \midrule
    Qwen  &   574 & 16.6\% & 13.9\% & 69.5\% \\
    Gemma &   516 & 18.0\% & 11.2\% & 70.7\% \\
    Muse  &   579 & 37.3\% &  9.3\% & 53.4\% \\
    GLM   & 1,935 & 19.1\% & 30.1\% & 50.9\% \\
    \bottomrule
  \end{tabular}
\end{table}

\paragraph{GLM under recommended inference settings.} To further assess whether GLM's low performance depended on our inference settings configuration (\Cref{sec:reasoning-results}), we repeated the evaluation using its recommended recipe in both rule induction and rule execution. Our original configuration used temperature $1.0$, top-$p=0.95$, top-$k=20$, a repetition penalty of $1.0$, and a maximum of 32k generated tokens. The recommended recipe instead uses temperature $0.8$, top-$p=0.6$, top-$k=2$, a repetition penalty of $1.1$, and a shorter generation budget of 16k tokens. Thinking remained enabled, and we retained the pinned checkpoint, prompts, inputs, seed~42, 64k-token context limit, and scoring policy. We regenerated all rules for the same 160 tasks under each of the five support conditions (\Cref{tab:reasoning-input-conditions}) and passed each new rule to its corresponding execution request.

The recommended recipe yielded decreased or on-par performances. Exact query counts changed from 37 to 36 for integer grids, 31 to 19 for duplicated integers, 54 to 41 for integers plus rendered grids, 50 to 43 for integers plus photographs, and 44 to 45 for all three views, each out of 480 queries. Accuracy thus remained between 3.96\% and 9.38\%, with only one to three fully solved tasks per condition. GLM's low performance therefore persisted under the recommended recipe.

\paragraph{Execution with ground-truth rules.}
To examine whether failures persist when rule induction is bypassed, we supplied each model with the human-provided ground-truth rule, a fixed color-to-integer legend (because some human-made rules are expressed with color terms), and the integer support pairs, and asked it to predict the query outputs. Across all 160 tasks, exact query accuracy reached 79.8\%
for Qwen, 84.0\% for Gemma, 89.6\% for Muse, and 13.5\% for GLM, compared with 70.6\%, 66.5\%, 67.9\%, and 7.7\% from rules produced by the models from integer-grid supports alone. Supplying the ground-truth rule thus improved performance for all four models, particularly Gemma and Muse. This also surpassed performance obtained from rules inferred from all three representations (the strongest condition for Qwen, Gemma, and Muse), by 1.5 percentage points for Qwen, 6.5 for Gemma, 15.0 for Muse, and 4.4 for GLM. Let us note that these scores are not necessarily an execution ceiling. Indeed, human-written rules may leave some conventions implicit, and models must still interpret and apply them correctly to each query (which can be edge cases sometimes). In that vein, we further obtained that, even with these ground-truth rules, removing integer supports for rule execution reduced query accuracy to 74.0\%, 73.8\%, 58.8\%, and 10.0\% for Qwen,
Gemma, Muse, and GLM, respectively (we further examine their role with model-induced rules in
\Cref{sec:supp-task-transfer}). All in all, GLM remained weak when given the ground-truth rule, indicating that its difficulties extend beyond rule induction to interpreting and executing the transformation on integer grids.

\subsection{Rule Transfer and Execution}
\label{sec:supp-task-transfer}

\paragraph{Transfer across models.} \Cref{tab:conceptarc-transfer-task-matrix} complements the query-level transfer results with fully solved task counts on the same 64 tasks. A task counts as solved when all three query predictions are exact. Rules inferred from all three representations yielded more fully solved tasks in ten of the twelve cross-model pairings.

\begin{table}[!htbp]
  \centering
  \small
  \setlength{\tabcolsep}{3pt}
  \caption{\textbf{Fully solved tasks by rule author (row) and executor (column)},
  out of 64 per pairing. Each cell shows the count for Grids
  followed by All three. Diagonal cells reuse the original
  same-model runs.}
  \label{tab:conceptarc-transfer-task-matrix}
  \begin{tabular}{@{}lrrrr@{}}
    \toprule
    Author & Qwen & Gemma & Muse & GLM \\
    \midrule
    Qwen & \(32\to41\) & \(29\to38\) & \(35\to39\) & \(7\to9\) \\
    Gemma & \(33\to41\) & \(31\to39\) & \(28\to37\) & \(3\to7\) \\
    Muse & \(39\to37\) & \(29\to30\) & \(32\to34\) & \(5\to3\) \\
    GLM & \(9\to13\) & \(7\to15\) & \(11\to16\) & \(1\to1\) \\
    \bottomrule
  \end{tabular}
\end{table}

\paragraph{Transfer from photographs to integer grids.} The human study that we conducted assesses whether rules inferred from photographs explain the support pairs, independently of their execution. To connect this assessment with our grid-based evaluation, we also asked each model to apply its photo-induced rules to integer query grids. We supplied an explicit mapping between scene objects and integer values (\eg, white daisies correspond to value~3 and the background to value~0), together with the original integer support pairs. We used the same 64-task subset as above. Exact query accuracy reached 74.5\% for Qwen, 64.6\% for Gemma, 67.2\% for Muse and 6.2\% for GLM. On the same tasks, rules inferred from integer grids yielded 72.4\%, 67.7\%, 68.8\%, and 9.9\%, respectively. Thus, photo-induced responses supported integer-grid execution at similar observed accuracies. However, the presence of integer supports during rule execution may help the model interpret or correct the provided rule, or even independently recover it. We therefore examine the role of the information provided during execution below.

\paragraph{Role of supports and accompanying information.} Our default rule execution setting provides the model with the integer support pairs, as done usually in ARC-like evaluations (although without separating rule induction and execution). We also pass the complete structured induction response, as described in \Cref{sec:supp-support-representations}. To assess the contribution of these inputs, we compared rule execution with and without integer supports, using either the complete response or only its \texttt{rule} field. We applied these controls to responses inferred from integer grids, all three representations, and photographs. These ablations use the same 64-task subset as previously.

When using integer supports for rule execution, restricting the response to its \texttt{rule} field changed exact query accuracy by between $-2.6$ and $+3.6$ percentage points in 11 of the 12 model $\times$ rule-source combinations. The exception was Gemma with rules inferred from all three representations, for which accuracy decreased by 6.8 points. Retaining the accompanying fields therefore did not consistently improve nor degrade accuracy across models and rule sources. Importantly, rules inferred from all three representations still outperformed grid-induced rules when only the \texttt{rule} field was supplied, by 4.2, 5.7, 10.4, and 5.2 percentage points for Qwen, Gemma, Muse, and GLM, respectively. Thus, the benefit of visual supports goes beyond the accompanying fields.

Without supports, these additional fields sometimes mattered a lot. For Muse, removing them reduced accuracy by 14.1 percentage points for rules inferred from all three representations and 15.1 points for photo-induced rules. Removing the supports themselves also particularly affected execution from photo-induced responses: with the complete response retained, accuracy decreased by 10.9 points for Qwen, 13.5 for Gemma, and 13.0 for Muse, while GLM remained stable (yet weak). This constitutes a particularly difficult transfer scenario: the rule was inferred from photorealistic supports, but must be applied to integer queries using an explicit mapping, without leveraging any integer input--output examples. Nevertheless, Qwen, Gemma, and Muse achieved query accuracies of 63.5\%, 51.0\%, and 54.2\%, respectively, and fully solved 45.3\%, 39.1\%, and 35.9\% of the evaluated tasks. These results suggest that models can transfer photo-induced rules to integer grids, adapting their application at test time through an explicit mapping, even without integer support pairs.

\paragraph{Robustness across random seeds.} 
To assess whether the observed improvements depended on the random seed used, we repeated both rule induction and rule execution using four additional seeds, yielding five runs in total on the same predefined 64-task subset. We compared integer grids alone with all three representations, retaining our default protocol: the complete induction response and integer support pairs were supplied during execution. Across seeds, all three representations improved exact query accuracy by $5.83 \pm 4.99$ percentage points for Qwen, $6.77 \pm 3.01$ for Gemma, and $5.62 \pm 2.45$ for Muse (mean $\pm$ sample standard deviation of the paired gains across five seeds). GLM remained weak, with no average improvement in query accuracy ($-0.10 \pm 3.00$). These results support the persistence of the query-level benefits across seeds for the three stronger models.

\subsection{Results by Concept}
\label{sec:supp-results-by-concept}
Relative to integer grids alone, all three representations increased
the number of successful query predictions on 11 concepts for Qwen, 13 for Gemma,
11 for Muse, and 8 for GLM (see \Cref{tab:conceptarc-concept-results}).
The largest average gains across models were for Order, Count, HorizontalVertical, and TopBottom3D and, on average, only FilledNotFilled was harmed. All four models improved on Order, Count, HorizontalVertical, and TopBottom2D. Interestingly, Order and Count are the only two concepts that require a ``second-order cognitive process'' to solve the tasks, that is, beyond the identification of the task and the objects of interest, they require an iterative algorithmic process to be solved. One hypothetical explanation is that visual supports make it easier to compare quantities and ranks across examples, which might not be easy to do from integer grids only. For Count, they may help models see that the output changes with the number of relevant objects. For Order, they may help models see that the output follows the objects' relative rank along a shared property, such as size or position. In both cases, the visual supports may help the model infer which quantity or ordering to compute when applying the rule to the query grids.

Likewise, All three modalities together increased the number of fully solved
tasks on 12 concepts for Qwen, 10 for Gemma, 9 for Muse, and 2 for GLM
(see \Cref{tab:conceptarc-concept-task-results}). Count had the largest
average gain, followed by Order and
TopBottom2D, TopBottom3D. All four models improved on
Order again. Let us note that, in both tables, averaged results are penalized by the very low GLM results, and are only used to sort the tables and to give a global trend of the per-concept results.

\begin{table*}[!tp]
  \centering
  \small
  \setlength{\tabcolsep}{3pt}
  \caption{\textbf{Exact query matches by ConceptARC concept} and model for integer grids only
  and All three modalities together. $\Delta$ is All three minus integer grids results. Each concept contributes 30 queries per model and condition. Concepts are ordered
  by the mean change in exact matches across the four models.}
  \label{tab:conceptarc-concept-results}
  \begin{tabular}{@{}l*{4}{rrr}:r@{}}
    \toprule
    & \multicolumn{3}{c}{Qwen 3.6} & \multicolumn{3}{c}{Gemma 4}
    & \multicolumn{3}{c}{Muse Glimmer} & \multicolumn{3}{c}{GLM 4.6} \\
    \cmidrule(lr){2-4} \cmidrule(lr){5-7} \cmidrule(lr){8-10} \cmidrule(lr){11-13}
    Concept & Grids & All three & $\Delta$ & Grids & All three & $\Delta$
            & Grids & All three & $\Delta$ & Grids & All three & $\Delta$
            & \shortstack{Mean $\Delta$\\(all models)} \\
    \midrule
    Order               &  19 &  22 & $+3$ &  11 &  22 & $+11$ &  17 &  24 & $+7$ &   1 &   3 & $+2$ & $+5.75$ \\
    Count               &  24 &  29 & $+5$ &  21 &  29 & $+8$ &  23 &  28 & $+5$ &   8 &   9 & $+1$ & $+4.75$ \\
    HorizontalVertical  &  21 &  23 & $+2$ &  20 &  26 & $+6$ &  22 &  27 & $+5$ &   1 &   3 & $+2$ & $+3.75$ \\
    TopBottom3D         &  14 &  17 & $+3$ &  13 &  23 & $+10$ &  19 &  22 & $+3$ &   2 &   1 & $-1$ & $+3.75$ \\
    ExtendToBoundary    &  21 &  26 & $+5$ &  22 &  26 & $+4$ &  22 &  23 & $+1$ &   0 &   0 & $0$ & $+2.50$ \\
    CleanUp             &  15 &  14 & $-1$ &  13 &  17 & $+4$ &  11 &  17 & $+6$ &   1 &   1 & $0$ & $+2.25$ \\
    Copy                &  22 &  23 & $+1$ &  16 &  21 & $+5$ &  17 &  20 & $+3$ &   2 &   2 & $0$ & $+2.25$ \\
    SameDifferent       &  24 &  27 & $+3$ &  20 &  22 & $+2$ &  19 &  25 & $+6$ &   7 &   4 & $-3$ & $+2.00$ \\
    TopBottom2D         &  25 &  28 & $+3$ &  25 &  26 & $+1$ &  26 &  27 & $+1$ &   4 &   7 & $+3$ & $+2.00$ \\
    AboveBelow          &  22 &  26 & $+4$ &  25 &  26 & $+1$ &  22 &  22 & $0$ &   1 &   2 & $+1$ & $+1.50$ \\
    InsideOutside       &  16 &  23 & $+7$ &  21 &  23 & $+2$ &  21 &  16 & $-5$ &   2 &   3 & $+1$ & $+1.25$ \\
    Center              &  24 &  24 & $0$ &  23 &  25 & $+2$ &  23 &  22 & $-1$ &   3 &   3 & $0$ & $+0.25$ \\
    CompleteShape       &  20 &  19 & $-1$ &  24 &  24 & $0$ &  19 &  21 & $+2$ &   0 &   0 & $0$ & $+0.25$ \\
    MoveToBoundary      &  21 &  25 & $+4$ &  20 &  16 & $-4$ &  21 &  20 & $-1$ &   1 &   3 & $+2$ & $+0.25$ \\
    ExtractObjects      &  25 &  25 & $0$ &  22 &  24 & $+2$ &  23 &  20 & $-3$ &   0 &   1 & $+1$ & $0.00$ \\
    FilledNotFilled     &  26 &  25 & $-1$ &  23 &  22 & $-1$ &  21 &  24 & $+3$ &   4 &   2 & $-2$ & $-0.25$ \\
    \midrule
    Total               & 339 & 376 & $+37$ & 319 & 372 & $+53$ & 326 & 358 & $+32$ &  37 &  44 & $+7$ & $+32.25$ \\
    \bottomrule
  \end{tabular}
\end{table*}

\begin{table*}[!tp]
  \centering
  \small
  \setlength{\tabcolsep}{3pt}
  \caption{\textbf{Fully solved tasks by ConceptARC concept} and model. A task
  counts as solved when all three query predictions are exact. Each
  concept contributes ten tasks per model and condition. Concepts are
  ordered by the mean change from integer grids to All three across models.}
  \label{tab:conceptarc-concept-task-results}
  \begin{tabular}{@{}l*{4}{rrr}:r@{}}
    \toprule
    & \multicolumn{3}{c}{Qwen 3.6} & \multicolumn{3}{c}{Gemma 4}
    & \multicolumn{3}{c}{Muse Glimmer} & \multicolumn{3}{c}{GLM 4.6} \\
    \cmidrule(lr){2-4} \cmidrule(lr){5-7} \cmidrule(lr){8-10} \cmidrule(lr){11-13}
    Concept & Grids & All three & $\Delta$ & Grids & All three & $\Delta$
            & Grids & All three & $\Delta$ & Grids & All three & $\Delta$
            & \shortstack{Mean $\Delta$\\(all models)} \\
    \midrule
    Count               &  6 &  9 & $+3$ &  6 &  9 & $+3$ &  6 &  8 & $+2$ &  1 &  0 & $-1$ & $+1.75$ \\
    Order               &  5 &  6 & $+1$ &  2 &  4 & $+2$ &  3 &  5 & $+2$ &  0 &  1 & $+1$ & $+1.50$ \\
    TopBottom2D         &  7 &  9 & $+2$ &  7 &  7 & $0$ &  6 &  8 & $+2$ &  0 &  1 & $+1$ & $+1.25$ \\
    TopBottom3D         &  2 &  3 & $+1$ &  1 &  4 & $+3$ &  3 &  4 & $+1$ &  0 &  0 & $0$ & $+1.25$ \\
    ExtendToBoundary    &  4 &  6 & $+2$ &  4 &  6 & $+2$ &  4 &  4 & $0$ &  0 &  0 & $0$ & $+1.00$ \\
    HorizontalVertical  &  6 &  5 & $-1$ &  5 &  8 & $+3$ &  6 &  8 & $+2$ &  0 &  0 & $0$ & $+1.00$ \\
    Copy                &  4 &  5 & $+1$ &  3 &  4 & $+1$ &  3 &  4 & $+1$ &  0 &  0 & $0$ & $+0.75$ \\
    FilledNotFilled     &  7 &  8 & $+1$ &  5 &  6 & $+1$ &  4 &  5 & $+1$ &  0 &  0 & $0$ & $+0.75$ \\
    InsideOutside       &  2 &  5 & $+3$ &  4 &  5 & $+1$ &  4 &  3 & $-1$ &  0 &  0 & $0$ & $+0.75$ \\
    SameDifferent       &  7 &  8 & $+1$ &  6 &  5 & $-1$ &  5 &  7 & $+2$ &  0 &  0 & $0$ & $+0.50$ \\
    AboveBelow          &  4 &  8 & $+4$ &  7 &  6 & $-1$ &  6 &  4 & $-2$ &  0 &  0 & $0$ & $+0.25$ \\
    CleanUp             &  2 &  1 & $-1$ &  2 &  3 & $+1$ &  1 &  2 & $+1$ &  0 &  0 & $0$ & $+0.25$ \\
    Center              &  5 &  6 & $+1$ &  5 &  5 & $0$ &  4 &  4 & $0$ &  1 &  0 & $-1$ & $0.00$ \\
    ExtractObjects      &  6 &  6 & $0$ &  5 &  6 & $+1$ &  5 &  4 & $-1$ &  0 &  0 & $0$ & $0.00$ \\
    CompleteShape       &  5 &  4 & $-1$ &  6 &  6 & $0$ &  6 &  6 & $0$ &  0 &  0 & $0$ & $-0.25$ \\
    MoveToBoundary      &  5 &  7 & $+2$ &  4 &  3 & $-1$ &  5 &  3 & $-2$ &  0 &  0 & $0$ & $-0.25$ \\
    \midrule
    Total               & 77 & 96 & $+19$ & 72 & 87 & $+15$ & 71 & 79 & $+8$ &  2 &  2 & $0$ & $+10.50$ \\
    \bottomrule
  \end{tabular}
\end{table*}

\section{Additional Human Study Results}
\label{sec:humanstudy-extra}

\paragraph{Correctness under unanimous agreement.}
The finding that most photo-induced rules (82\% in \Cref{tab:photo-rule-human-ratings}) explain the supports also holds when requiring unanimous agreement: all three raters judged 372 of 640 rules correct (58.1\%). These account for 70.9\% of the 525 rules accepted by majority vote. Thus, the overall finding does not depend solely on accepting rules with a two-to-one majority.

\paragraph{Validation of automated query judgments.}
To assess the automated evaluation of photo-query predictions, we compared GPT-6.1 Sol's judgments with our ratings on a subset of queries. The comparison covered 300 predictions. Agreement on whether a prediction was correct reached 88.6\%, compared with 79.7\% for always predicting correct. Agreement across the original categories (correct, partially correct, incorrect, and uncertain) was 74.0\%. These results support using the judge for an exploratory assessment of correctness, while showing that finer distinctions remain less reliable, so they should be interpreted cautiously. Validation against an independent panel would require additional annotation funding beyond the budget available for this study
and is left for future work.